\documentclass[a4paper,twoside]{article}

\usepackage{epsfig}
\usepackage{subcaption}
\usepackage{calc}
\usepackage{amssymb}
\usepackage{amstext}
\usepackage{amsmath}
\usepackage{amsthm}
\usepackage{multicol}
\usepackage{pslatex}
\usepackage{apalike}
\usepackage{algorithm2e}
\usepackage[bottom]{footmisc}
\usepackage{booktabs}
\usepackage[table]{xcolor}
\usepackage{SCITEPRESS}     

\begin{document}

\title{When Segmentation Shapes Explanation: A Preliminary Study of LIME Reliability in Administrative Document Image Classification}

\author{\authorname{Quentin Telnoff\sup{1, 2}\orcidAuthor{0009-0009-1364-6242}, Emanuela Boros\sup{2}\orcidAuthor{0000-0001-6299-9452}, Mickael Coustaty\sup{2}\orcidAuthor{0000-0002-0123-439X},\\ Robin Jarry\sup{1}\orcidAuthor{0000-0003-4118-3619}, Fabrice Crohas\sup{1}, and Antoine Doucet\sup{2, 3}\orcidAuthor{0000-0001-6160-3356}}
\affiliation{\sup{1}Itesoft, F-30470, Aimargues, France}
\affiliation{\sup{2}University of La Rochelle, L3i, F-17000, La Rochelle, France}
\affiliation{\sup{3}Faculty of Computer and Information Science (FRI), University of Ljubljana, Slovenia}
}


\abstract{Local post-hoc explanations are widely used to interpret deep document classifiers, yet their reliability depends on design choices rarely examined jointly. We present a controlled empirical study of LIME on RVL-CDIP using a ResNet-50 classifier, investigating segmentation, masking baseline, distance function, kernel width, model output, and perturbation budget. We evaluate explanations through consistency, correctness, and local fidelity properties. Segmentation strongly affects stability by defining the interpretable representation and its dimensionality, while the perturbation budget governs the variability of surrogate estimates. Coarse grids and OCR-based representations achieve stable explanations with fewer perturbations than finer superpixel or hybrid segmentations. OCR-derived regions additionally align with document text, although their observed advantage partly reflects lower dimensionality rather than semantic structure alone. Our findings highlight interactions between representation, sampling, and locality, providing practical guidance for configuring LIME for document images.}

\onecolumn \maketitle \normalsize \setcounter{footnote}{0}
\begingroup
\renewcommand{\thefootnote}{}%
\footnotetext{Accepted at the 19th International Conference on Agents and Artificial Intelligence (ICAART 2027), Valletta, Malta, February 23--25, 2027.}%
\endgroup
\vfill

\section{\uppercase{Introduction}}
\label{sec:intro}

Document image classification is a central task in document AI, supporting applications such as administrative automation, invoice processing, legal and business document routing, and archival analysis. Deep neural networks achieve strong predictive performance on this task, but accuracy alone offers limited insight into the evidence underlying their predictions. In practical deployments, users also need to assess whether a classifier relies on meaningful document content or exploits spurious visual cues. This need motivates explanation methods that make individual predictions easier to inspect and evaluate~\cite{doshi-velez_towards_2017,yang_survey_2023}.

Local post-hoc explanation methods address this need by attributing a prediction to features of a particular input without modifying the trained classifier. Among these methods, local interpretable model-agnostic explanations (LIME) is widely used because it can explain black-box models across tabular, textual, and image data~\cite{ribeiro_why_2016}. LIME generates perturbed versions of an input, queries the classifier, and fits a interpretable surrogate model in a weighted local neighbourhood, whose coefficients serve as feature attributions. Although this procedure is conceptually straightforward, its explanations depend on several interacting choices like the interpretable representation, perturbation distribution, masking baseline, locality definition, kernel width, surrogate model, or number of perturbation samples~\cite{garreau_explaining_2020,visani_statistical_2020,amparore_trust_2021,tan_glime_2023}.

These dependencies are particularly consequential for document images, especially with respect to the choice of segmentation, since it defines the interpretable units on which the surrogate model is trained. When applied to natural images, LIME commonly relies on generic superpixel algorithms, such as SLIC~\cite{achanta2012slic} or Quickshift~\cite{vedaldi2008quick}, to define its interpretable features. These algorithms group pixels according to visual similarity and spatial proximity, under the assumption that a strong color variation typically marks the boundary between two homogeneous regions. Documents, however, encode information through text regions, whitespace, alignment, tables, columns, headers, footers, stamps, signatures, and recurring layout conventions. Consequently, the regions derived from such visual variations need not correspond to meaningful document components. They may fragment text lines or merge unrelated regions, producing masks that disrupt document structure. Segmentation determines which content can be perturbed independently, as well as the dimensionality of the local regression problem. Previous studies have established that segmentation can substantially affect image explanation quality~\cite{schallner_effect_2019,pihlgren_segmentation_2025}, motivating closer examination of its role in document classification.

A substantial body of research has investigated the reliability of LIME and related attribution methods. Explanations can vary across repeated runs, respond inadequately to changes in model parameters, or appear plausible without faithfully reflecting model behaviour~\cite{adebayo_sanity_2020,burger2023your}. Several LIME variants address particular sources of this unreliability. S-LIME estimates the perturbation budget needed for stable explanations~\cite{zhou_s-lime_2021}, whereas DLIME constructs deterministic neighbourhoods~\cite{zafar_deterministic_2021}. OptiLIME examines the trade-off between stability and surrogate adherence~\cite{visani_optilime_2022}, and BayLIME introduces a Bayesian formulation~\cite{zhao_baylime_2021}. Other approaches revise neighbourhood geometry, sampling, and locality, including ALIME, MeLIME, GLIME, and stratified sampling~\cite{Shankaranarayana_Runje_2019,botari_local_2019,tan_glime_2023,Rashid_Amparore_Ferrari_Verda_2024}. Further work seeks to preserve feature dependencies and reduce unrealistic perturbations~\cite{jia_improving_2019,shi_modified_2020}. Collectively, these studies establish LIME as a configurable pipeline whose reliability depends on how its components are chosen and combined.

Despite these advances, explainability for document image classification remains comparatively underexplored. Recent studies report that generic attribution methods can perform poorly on document images and that classifiers may exploit document identification codes rather than meaningful content~\cite{agne2024reality}. DocXplain addresses the structure of documents directly by segmenting foreground and background elements before estimating their importance~\cite{saifullah_docxplain_2024}. These findings are especially relevant to RVL-CDIP, a widely used document classification benchmark~\cite{harley2015icdar}, for which prior work has identified label noise, ambiguous documents, train--test overlap, and spurious identification-code artifacts~\cite{larson_evaluation_2023,larson_spurious_2025}. Such limitations strengthen the need for reliable explanations that help distinguish meaningful evidence from dataset shortcuts.

In this paper, we investigate LIME reliability for administrative document image classification through a controlled empirical study of its design choices. We jointly examine segmentation, perturbation design, locality parameters, model outputs, and perturbation budgets, with particular attention to the relationship between interpretable-region dimensionality and surrogate estimation. We compare natural-image superpixels, coarse layout grids, and OCR-derived regions to distinguish the effects of granularity from those of a document-oriented representation. We then evaluate the resulting explanations using complementary measures of consistency, correctness, and local fidelity.  
Our results show that reliable document explanations require careful configuration of the interpretable regions and the sampling process, with segmentation dimensionality playing a central role in explanation stability and sampling requirements.

\section{\uppercase{Methodology}}

\subsection{Problem Setting}\label{sec:problem-setting}

Let $f: \mathcal{X} \rightarrow \mathcal{Y}$ be a document image classifier, where $\mathcal{X}$ denotes the space of document images and $\mathcal{Y}$ the class probabilities. Given an input image $x \in \mathcal{X}$ and a predicted class of interest, LIME explains the prediction by constructing a local interpretable model around $x$ based on perturbed versions of the input~\cite{ribeiro_why_2016}. In the image setting, the LIME methodology is divided into three steps.

\paragraph{Segmentation.}

The original image is partitioned into patches called superpixels. Let $\mathcal{S}$ be a segmentation algorithm. For each pixel $p \in x$, there exists a unique index $i \in \{1, \ldots, d\}$ such that $\mathcal{S}(p) = i$, where $d$ is the total number of superpixels, which depends on both the input image and the chosen algorithm.

\paragraph{Perturbation and Sampling.} 

To capture the behaviour of $f$ in the neighbourhood of $x$, data are generated around $x$ by selectively keeping certain super-pixels visible while masking others with a predefined reference colour $c$. Formally, a binary vector $z \in \{0, 1\}^d$ is sampled according to a specified probability distribution $\mathcal{L}$. A perturbed image $\tilde{x} \in \mathcal{X}$ is then constructed by retaining the super-pixels where $z_i = 1$ and occluding those where $z_i = 0$ with the reference colour $c$.

\paragraph{Attribution.}

LIME then fits a weighted regression interpretable model in the interpretable space $\{0,1\}^d$.

We draw $N$ binary vectors $z^{(i)} \sim \mathcal{L}$, map them to perturbed
images $\tilde{x}^{(i)}$, and query the classifier to obtain the probability
$p^{(i)} \in (0,1)$ of the class of interest, yielding the dataset
$\mathcal{D} = \{(z^{(i)}, p^{(i)})\}_{i=1}^{N}$. Each sample is weighted by its
proximity to the original image through the kernel
$\pi(z) = \exp\bigl(-D(\mathbf{1}_d, z)/\sigma^2\bigr)$, where $D$ is a distance,
$\mathbf{1}_d$ the all-ones vector (unperturbed image), and $\sigma^2 > 0$ the
kernel bandwidth. A surrogate $g$ is selected from a family $G$ of linear models by solving
\begin{equation}\label{eq:optimizationproblem}
\hat{g} = \arg\min_{g \in G} \sum_{(z,\, p)\,\in\,\mathcal{D}}
\pi(z) \bigl(g(z) - p\bigr)^2 + \Omega(g),
\end{equation}
where $\Omega(g)$ penalises the complexity of $g$. The attribution vector
$\xi(x) \in \mathbb{R}^d$ contains the coefficients of $\hat{g}$, one per
superpixel.

\subsection{Segmentation Strategies}\label{sec:segmentation-strategies}

We compare two families of segmentation strategies: generic superpixel segmentations and document-aware segmentations. Each strategy defines a segmentation function $\mathcal{S}$, and therefore induces a specific set of interpretable regions and a specific dimensionality $d$ for the perturbation space $ \{0,1\}^d$.

\begin{figure}[ht]
    \centering
    \setlength{\fboxsep}{0pt}   
    \setlength{\fboxrule}{0.8pt} 
    \begin{subfigure}{0.48\linewidth}
        \fbox{\includegraphics[width=\dimexpr\linewidth-2\fboxrule\relax]{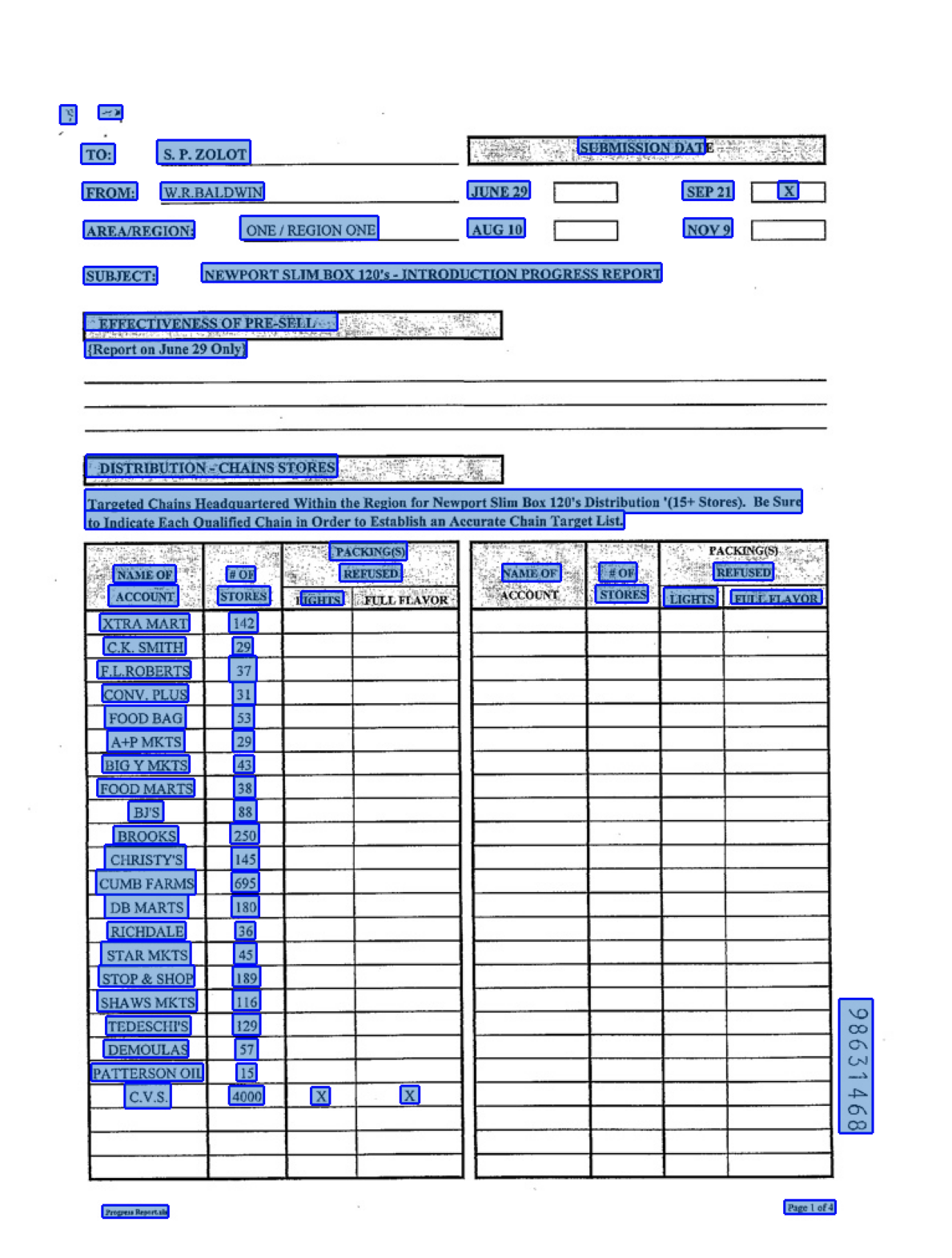}}
        \caption{BBs only}
        \label{fig:ocronly_seg}
    \end{subfigure}\hfill
    \begin{subfigure}{0.48\linewidth}
        \fbox{\includegraphics[width=\dimexpr\linewidth-2\fboxrule\relax]{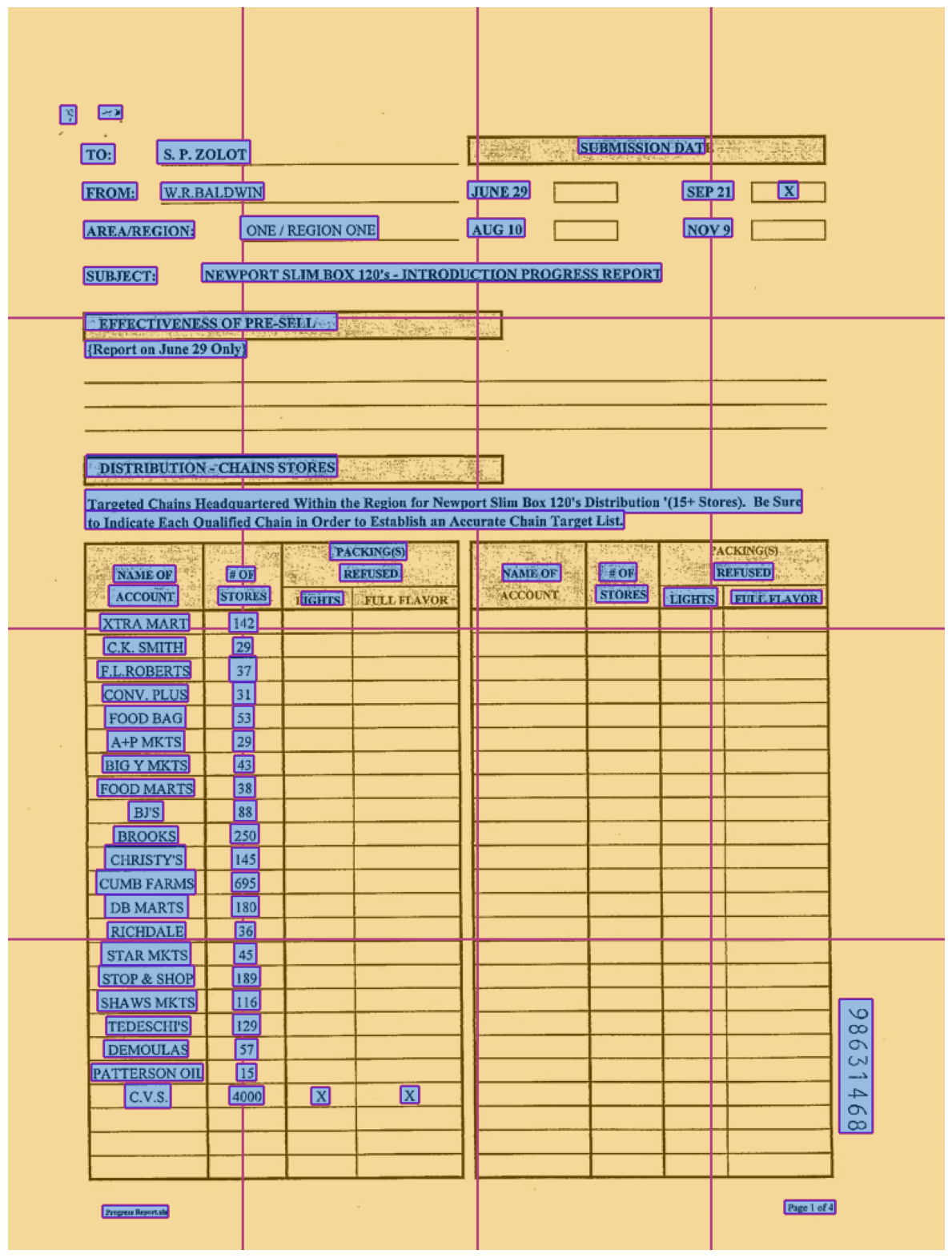}}
        \caption{BBs w/ Grid}
        \label{fig:bbs-grid_seg}
    \end{subfigure}
\caption{Document-aware segmentations. (a) OCR bounding boxes define text-aligned regions (blue). (b) The hybrid segmentation combines these OCR boxes (blue) with the cells of a regular layout grid from which OCR regions have been removed (red lines).}
\label{fig:document-aware-segmentation}
\end{figure}

\paragraph{Superpixel-based segmentations.}
We first consider two standard image segmentation methods commonly used with image-based LIME. \textbf{Quickshift} approximates kernelised mean-shift in a joint spatial-colour feature space to produce multiscale hierarchical segmentations~\cite{vedaldi2008quick}. \textbf{SLIC} applies K-means in a similar spatial-colour space to produce compact superpixels that are frequently used as interpretable regions in LIME~\cite{achanta2012slic}. These methods group pixels according to low-level visual similarity and do not explicitly account for document structure.

\paragraph{Document-aware segmentations.}
We consider segmentation strategies designed to better match document structure. OCR bounding boxes extracted with PaddleOCR~\cite{cui2025paddleocr} define the \textbf{BBs only} segmentation, whose regions correspond to detected textual components. We also use a uniform $n_r \times n_c$ layout grid, denoted \textbf{Grid $n_r \times n_c$ w/o BBs}. Finally, we combine OCR and grid information to form the hybrid \textbf{BBs w/ Grid} segmentation (Figure~\ref{fig:document-aware-segmentation}). These strategies provide interpretable regions aligned with both textual content and page layout.

\subsection{Evaluation Strategy}
\label{sec:evaluation-strategy}
Assessing the reliability of LIME explanations requires more than visual inspection. Explanation quality is rarely supported by ground-truth annotations, and no single criterion captures all aspects of reliability~\cite{nauta_anecdotal_2023}. Surveys and evaluation toolkits therefore recommend assessing several complementary properties, while accounting for the influence of perturbation protocols and aggregation choices~\cite{nauta_anecdotal_2023,hedstrom_quantus_2023}. 

\paragraph{Consistency.}
Consistency measures the stability of LIME explanations under repeated
execution~\cite{visani_statistical_2020,amparore_trust_2021}. For a given
instance $x$, we run the same LIME algorithm $R$ times with identical
hyperparameters; only the randomly drawn perturbation samples change from one
run to the next. We then compute the average pairwise Spearman rank correlation
$\rho_s$ between the resulting attribution vectors
$\xi^{(a)}(x) \in \mathbb{R}^d$, $a = 1,\ldots,R$:
$\mathrm{Cons}(x,\mathcal{S}) = \frac{2}{R(R-1)} \sum_{a<b}
\rho_s\bigl(\xi^{(a)}(x),\xi^{(b)}(x)\bigr)$.

\paragraph{Correctness.}
Correctness evaluates whether the regions ranked as important by LIME affect the classifier output. We use the standard deletion and insertion metrics~\cite{petsiuk_rise_2018,nauta_anecdotal_2023}. Let $f_y$ be the classifier output for the explained class $y$, and $\tau$ the ordering of regions by decreasing attribution, $\xi_{\tau_1} \geq \cdots \geq \xi_{\tau_d}$. Both metrics are the normalised area under the curve of $f_y$ as regions are masked or restored following $\tau$:
\begin{itemize}
    \item \textbf{Deletion}: $\mathrm{Del}(x)=\frac{1}{d+1}\sum_{k=0}^{d} f_y(x^{\mathrm{del}}_k)$, where $x^{\mathrm{del}}_k$ is $x$ with its first $k$ regions masked with the reference colour $c$.
    \item \textbf{Insertion}: $\mathrm{Ins}(x)=\frac{1}{d+1}\sum_{k=0}^{d} f_y(x^{\mathrm{ins}}_k)$, where $x^{\mathrm{ins}}_k$ is the fully masked image with its first $k$ regions restored.
\end{itemize}
These complementary metrics assess whether highlighted regions affect the classifier output, not whether they are semantically meaningful for document interpretation.

\paragraph{Local Fidelity.}

Local fidelity measures how well the interpretable surrogate model approximates the black-box model in the sampled neighbourhood. We use the coefficient of determination $R^2$~\cite{Montgomery2021,tan_glime_2023}.

\section{\uppercase{Experimental Setup}}

\subsection{Data}
\label{sec:dataset_classifier}
We use RVL-CDIP, a standard document image classification benchmark containing 400,000 greyscale images evenly distributed across 16 classes~\cite{harley2015icdar}. Its diverse document layouts provide a suitable setting for examining LIME configurations. We keep the dataset fixed to isolate configuration effects within a controlled document domain.

For the explanation experiments, we select three visually and structurally related classes: \textit{Invoice}, \textit{Budget}, and \textit{Form}. Their tables, aligned text blocks, and numerical fields make them suitable for investigating segmentation in document explanations. We sample 20 correctly classified test images per class, yielding 60 images, and explain the model-predicted class $c = \arg\max_k f_k(x)$.

\subsection{Model}

We train a ResNet-50 initialised with ImageNet pre-trained weights~\cite{he2016deep}, replacing its final fully connected layer with a 16-class classification layer. The model is trained on the full training split and evaluated on the standard test split. We use this single architecture, selected following~\cite{agne2024reality}, as the black-box model $f$ to isolate the effects of LIME design choices, particularly segmentation.

\subsection{LIME Configurations}

\paragraph{Segmentation.}
As outlined in Section~\ref{sec:segmentation-strategies}, for {superpixel-based segmentations}, we use the 1) \textbf{Quickshift} and 2) \textbf{SLIC} algorithms with the default hyperparameters. In addition, for Document-aware segmentation, we decide to study 3) \textbf{BBs only} 4) \textbf{Grid $4\times4$ w/o BBs} 5) BBs w/ Grid $1\times1$ 6) BBs w/ Grid $4\times4$ 7) BBs w/ Grid $10\times10$ 8) BBs w/ Grid $20\times10$ 9) BBs w/ Grid $30\times10$.

\paragraph{Perturbation.}
The probability distribution $\mathcal{L}$ used to sample the binary vectors is the uniform distribution $\mathcal{U}(\{0,1\}^d)$. In addition, we investigate different reference colours $c$: 1) black, 2) white, and 3) mean pixel values.

\paragraph{Attribution.}
We use unregularised linear surrogate models, with $\Omega(g)=0$, and compare Euclidean and cosine distances. We vary the kernel width as $\sigma \in \{0.1, 0.3, 0.7, 1\}$ and compare raw logits with softmax outputs. The perturbation budget ranges from $N=100$ to $9{,}000$, in increments of $100$ up to $1{,}000$ and $1{,}000$ thereafter.

\begin{figure*}[t]
    \centering
    \includegraphics[width=0.75\textwidth]{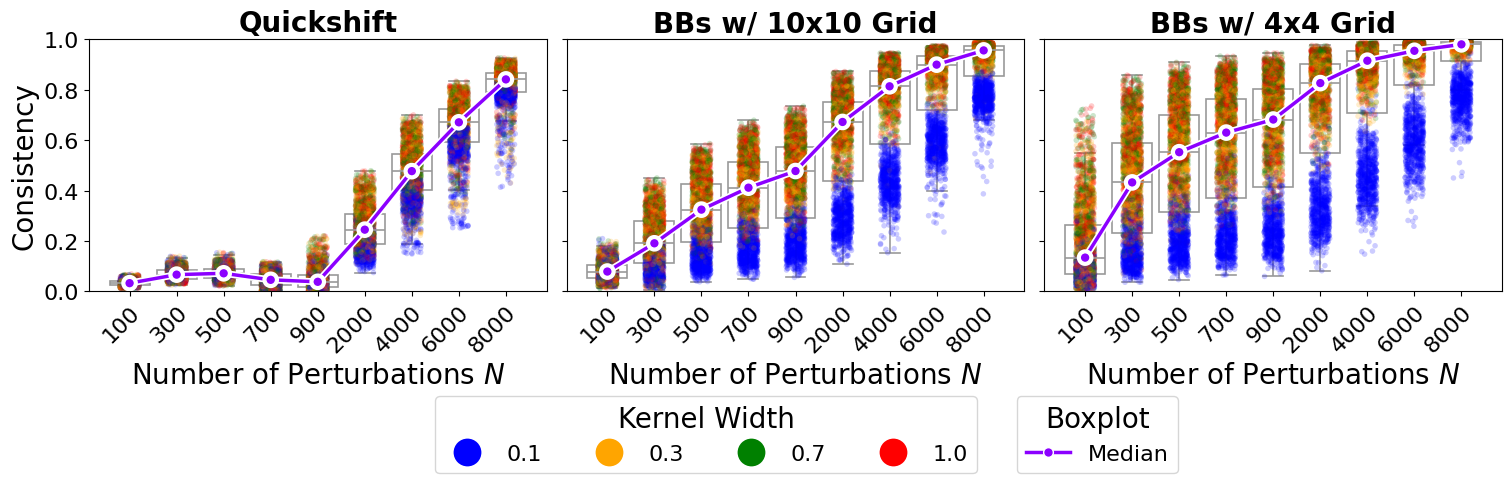}
    \caption{Consistency vs.\ perturbation budget $N$ for three representative segmentation strategies: Quickshift, BBs w/ 10$\times$10 Grid and BBs w/ 4$\times$4 Grid. Colours indicate the kernel width $\sigma$ used to weight perturbations when fitting the surrogate model.}
    \label{fig:impact-of-number-of-perturbation-on-consistency}
\end{figure*}

\begin{figure*}[ht]
    \centering
    \includegraphics[width=.9\linewidth]{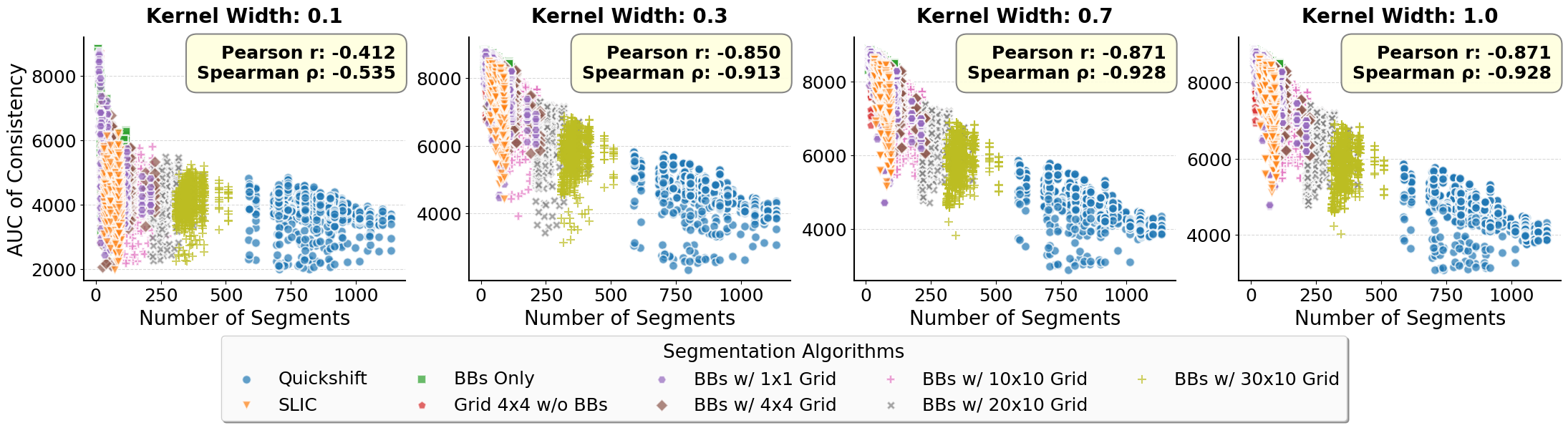}
    \caption{Relationship between segmentation dimensionality $d$ and LIME consistency. Each point reports the area under the Spearman-consistency curve across perturbation budgets $N$ for one image and configuration. Higher AUC indicates faster convergence toward stable explanations.}
    \label{fig:nb_segment_vs_consistency}
\end{figure*}

\section{\uppercase{RESULTS}}

\paragraph{Impact of the Number of Perturbations $N$ on Consistency.}
Figure~\ref{fig:impact-of-number-of-perturbation-on-consistency} shows that increasing $N$ generally improves explanation consistency. Coarse segmentations achieve high consistency with fewer perturbations, whereas finer representations, such as BBs w/ $10\times10$ Grid and Quickshift, converge more gradually. Very small kernel widths further slow convergence by assigning substantial weight to fewer samples (Blue points in Figure~\ref{fig:impact-of-number-of-perturbation-on-consistency}). To quantify the relationship with segmentation dimensionality, we compute the AUC of consistency over perturbation budgets and plot it against the number of segments $d$ (Figure~\ref{fig:nb_segment_vs_consistency}). For sufficiently large kernel widths, both Spearman and Pearson correlations are strongly negative (approximately $-0.9$), indicating that higher-dimensional representations require larger budgets to achieve stable explanations. LIME consistency therefore depends jointly on perturbation budget, segmentation dimensionality, and kernel width.

\begin{figure*}[ht]
    \centering
    \begin{subfigure}{\linewidth}
        \centering
        \includegraphics[width=.9\linewidth]{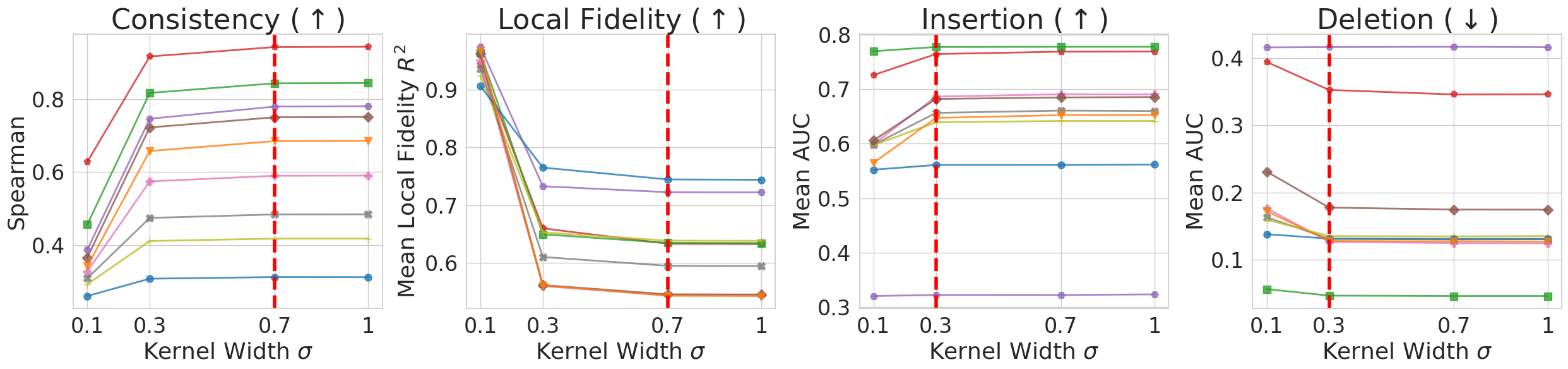}
        \caption{Effect of the kernel width $\sigma$.}
        \label{fig:influence-sigma-on-lf-and-cm}
    \end{subfigure}

    \vspace{0.5em}

    \begin{subfigure}{\linewidth}
        \centering
        \includegraphics[width=0.86\linewidth]{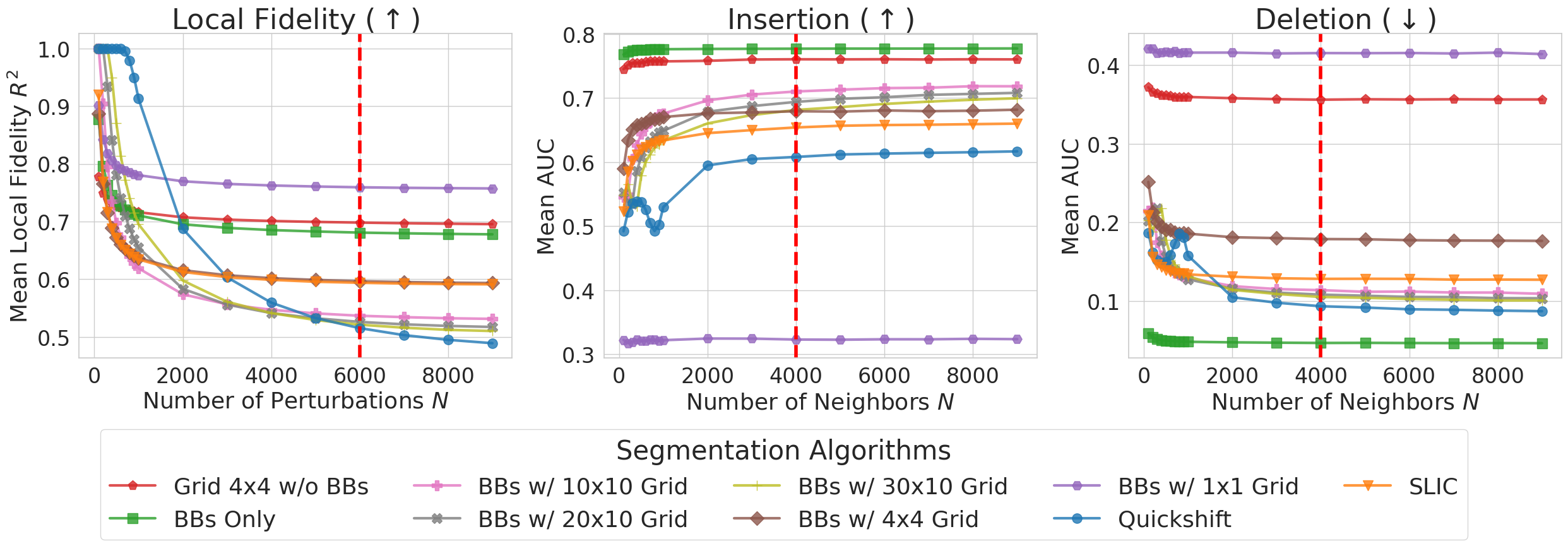}
        \caption{Effect of the perturbation budget $N$.}
        \label{fig:influence-n-on-lf-and-cm}
    \end{subfigure}

    \caption{Effect of the surrogate hyperparameters on the metrics. (a) Variation of the metrics as a function of the kernel width $\sigma$. (b) Variation of the metrics as a function of the perturbation budget $N$. The red dashed lines indicate empirical stabilisation regions identified from the observed trends and statistical comparisons.}
    \label{fig:influence-sigma-and-n}
\end{figure*}

\paragraph{Impact of the Number of Perturbations $N$ on Local Fidelity and Correctness.}
Figure~\ref{fig:influence-n-on-lf-and-cm} shows that insertion scores increase and deletion scores decrease before stabilising around $N=4{,}000$, while local fidelity decreases before reaching a comparatively stable regime around $N=6{,}000$. For each segmentation strategy, ANOVA tests detect no statistically significant differences across budgets within these higher-budget regimes ($p>0.05$). We interpret these values as empirical stabilisation regions within our experimental setting, rather than universal convergence thresholds.

\paragraph{Impact of Kernel Width.}
Kernel width $\sigma$ controls the locality of the surrogate fit. Small values assign substantial weight only to perturbations close to the original image, effectively reducing the number of samples contributing to the regression. In our experiments (Figure~\ref{fig:influence-sigma-on-lf-and-cm}), kernel width mainly affects explanation quality at small values of $\sigma$. Beyond moderate values, the evaluated metrics vary little. This suggests that kernel width is secondary to segmentation and perturbation budget. We therefore use $\sigma=1$ in the subsequent consistency analysis as a stability oriented setting.

\paragraph{Impact of the Norm.}
The distance function $D$ in the LIME kernel determines how perturbations are weighted according to their distance from the original image. Across configurations, Euclidean and cosine distances yield nearly identical consistency, deletion, insertion, and local fidelity results. Table~\ref{tab:consistency_correctness_results} likewise shows negligible differences in the aggregate correctness metrics. ANOVA tests are non-significant in all cases ($p>0.05$), indicating that the choice between Euclidean and cosine distance has little effect in this setting.

\begin{table*}[t]
    \centering
    \newcommand{\tv}[2]{$#1_{\pm#2}$}                          
    \newcommand{\tvb}[2]{$\mathbf{#1}_{\mathbf{\pm#2}}$}       
    \newcommand{\tvu}[2]{\underline{$#1_{\pm#2}$}}            
    \newcommand{\tcG}{\cellcolor{green!25}}
    \newcommand{\tcY}{\cellcolor{yellow!18}}
    \newcommand{\tcR}{\cellcolor{red!18}}
    \newcommand{\tcN}{\cellcolor{gray!12}}
    \newcommand{\tblheads}{\textbf{Black} & \textbf{White} & \textbf{Mean} & \textbf{Logit} & \textbf{Probas} & \textbf{Euclidean} & \textbf{Cosine}}
    \newcommand{\tblgroups}[1]{\multicolumn{3}{c|}{\textbf{Color}} & \multicolumn{2}{c|}{\textbf{Model Output}} & \multicolumn{2}{#1}{\textbf{Norm}}}
    \caption{Mean and standard deviation of consistency and correctness metrics across the hyperparameters defined in Section~\ref{sec:problem-setting}, grouped by segmentation algorithm and hyperparameter category. Consistency is measured as the area under the Spearman consistency curve across perturbation budgets $N$ (higher values indicate faster convergence toward stable explanations). ANOVA and Tukey's HSD tests are used to assess statistical significance within each hyperparameter category. Bold values indicate significantly superior results; underlined values indicate statistically comparable best-performing groups. For colour only, an asterisk indicates that the marked baseline is significantly better than black but not significantly different from white (consistency), or significantly better than the other baselines on deletion.
    }
    \label{tab:consistency_correctness_results}
    \setlength{\tabcolsep}{2pt}
    \renewcommand{\arraystretch}{1.1}
    \resizebox{\textwidth}{!}{%
    \begin{tabular}{|l|ccc|cc|cc||ccc|cc|cc|}
    \hline
    \textbf{Segmentation} & \tblgroups{c||} & \tblgroups{c|} \\
    \textbf{Algorithm} & \tblheads & \tblheads \\
    \hline
    & \multicolumn{7}{c||}{\textbf{Consistency ($\uparrow$)}} & \multicolumn{7}{c|}{\textbf{Deletion ($\downarrow$)}} \\
    \hline
    Quickshift
      & \tcY\tv{.482}{.058} & \tcG\tvu{.542}{.054} & \tcG\tvu{.544}{.052} & \tcG\tvb{.543}{.052} & \tcY\tv{.502}{.064} & \tcN\tv{.519}{.066} & \tcN\tv{.526}{.057}
      & \tcG\tv{.070}{.050}\rlap{*} & \tcY\tv{.085}{.138} & \tcY\tv{.101}{.158} & \tcN\tv{.090}{.130} & \tcN\tv{.080}{.120} & \tcN\tv{.086}{.126} & \tcN\tv{.085}{.125} \\
    SLIC
      & \tcN\tv{.843}{.071} & \tcN\tv{.840}{.086} & \tcN\tv{.854}{.071} & \tcG\tvb{.876}{.064} & \tcY\tv{.815}{.076} & \tcN\tv{.845}{.077} & \tcN\tv{.846}{.077}
      & \tcG\tvb{.087}{.081} & \tcY\tv{.135}{.164} & \tcY\tv{.132}{.157} & \tcN\tv{.124}{.155} & \tcN\tv{.112}{.125} & \tcN\tv{.118}{.141} & \tcN\tv{.118}{.141} \\
    Grid 4x4 w/o BBs
      & \tcG\tvu{.980}{.012} & \tcY\tv{.969}{.036} & \tcG\tvu{.980}{.012} & \tcG\tvb{.981}{.022} & \tcY\tv{.972}{.024} & \tcN\tv{.977}{.023} & \tcN\tv{.976}{.024}
      & \tcG\tvb{.131}{.124} & \tcY\tv{.453}{.320} & \tcY\tv{.450}{.311} & \tcN\tv{.358}{.312} & \tcN\tv{.330}{.302} & \tcN\tv{.344}{.308} & \tcN\tv{.344}{.307} \\
    BBs Only
      & \tcN\tv{.944}{.042} & \tcN\tv{.942}{.046} & \tcN\tv{.943}{.047} & \tcG\tvb{.956}{.035} & \tcY\tv{.929}{.050} & \tcN\tv{.943}{.045} & \tcN\tv{.943}{.045}
      & \tcG\tvb{.031}{.028} & \tcY\tv{.045}{.051} & \tcY\tv{.056}{.059} & \tcN\tv{.047}{.051} & \tcN\tv{.041}{.045} & \tcN\tv{.044}{.049} & \tcN\tv{.044}{.048} \\
    BBs w/ 1x1 Grid
      & \tcY\tv{.886}{.078} & \tcG\tvu{.923}{.057} & \tcG\tvu{.920}{.057} & \tcG\tvb{.924}{.058} & \tcY\tv{.895}{.071} & \tcN\tv{.910}{.067} & \tcN\tv{.909}{.067}
      & \tcG\tvb{.352}{.187} & \tcY\tv{.431}{.330} & \tcY\tv{.464}{.319} & \tcN\tv{.415}{.291} & \tcN\tv{.416}{.288} & \tcN\tv{.415}{.290} & \tcN\tv{.416}{.290} \\
    BBs w/ 4x4 Grid
      & \tcY\tv{.868}{.064} & \tcG\tvu{.910}{.047} & \tcG\tvu{.908}{.049} & \tcG\tvb{.915}{.047} & \tcY\tv{.875}{.060} & \tcN\tv{.895}{.057} & \tcN\tv{.895}{.057}
      & \tcG\tvb{.132}{.097} & \tcY\tv{.167}{.169} & \tcY\tv{.194}{.186} & \tcN\tv{.173}{.167} & \tcN\tv{.155}{.147} & \tcN\tv{.164}{.158} & \tcN\tv{.164}{.157} \\
    BBs w/ 10x10 Grid
      & \tcY\tv{.797}{.057} & \tcY\tv{.794}{.063} & \tcG\tvb{.810}{.052} & \tcG\tvb{.825}{.048} & \tcY\tv{.775}{.057} & \tcN\tv{.800}{.058} & \tcN\tv{.800}{.058}
      & \tcG\tv{.079}{.051}\rlap{*} & \tcY\tv{.097}{.133} & \tcY\tv{.122}{.158} & \tcN\tv{.108}{.132} & \tcN\tv{.091}{.114} & \tcN\tv{.099}{.124} & \tcN\tv{.099}{.124} \\
    BBs w/ 20x10 Grid
      & \tcY\tv{.716}{.048} & \tcY\tv{.709}{.065} & \tcG\tvb{.726}{.058} & \tcG\tvb{.738}{.052} & \tcY\tv{.696}{.056} & \tcN\tv{.716}{.059} & \tcN\tv{.718}{.057}
      & \tcG\tv{.081}{.054}\rlap{*} & \tcY\tv{.092}{.135} & \tcY\tv{.116}{.156} & \tcN\tv{.105}{.134} & \tcN\tv{.088}{.113} & \tcN\tv{.096}{.124} & \tcN\tv{.097}{.125} \\
    BBs w/ 30x10 Grid
      & \tcY\tv{.642}{.041} & \tcG\tv{.654}{.063} & \tcG\tv{.666}{.061}\rlap{*} & \tcG\tvb{.674}{.051} & \tcY\tv{.634}{.055} & \tcN\tv{.653}{.058} & \tcN\tv{.655}{.056}
      & \tcN\tv{.086}{.055} & \tcN\tv{.090}{.135} & \tcN\tv{.108}{.138} & \tcN\tv{.101}{.121} & \tcN\tv{.088}{.111} & \tcN\tv{.095}{.117} & \tcN\tv{.095}{.116} \\
    \hline
    & \multicolumn{7}{c||}{\textbf{Insertion ($\uparrow$)}} & \multicolumn{7}{c|}{\textbf{Local Fidelity ($\uparrow$)}} \\
    \hline
    Quickshift
      & \tcR\tv{.089}{.061} & \tcG\tvu{.899}{.156} & \tcG\tvu{.868}{.201} & \tcN\tv{.619}{.407} & \tcN\tv{.619}{.401} & \tcN\tv{.618}{.404} & \tcN\tv{.619}{.404}
      & \tcR\tv{.201}{.063} & \tcG\tvu{.491}{.137} & \tcG\tvu{.473}{.135} & \tcG\tvb{.441}{.174} & \tcR\tv{.336}{.164} & \tcN\tv{.390}{.174} & \tcN\tv{.387}{.179} \\
    SLIC
      & \tcR\tv{.432}{.261} & \tcG\tvu{.813}{.222} & \tcG\tvu{.805}{.231} & \tcN\tv{.664}{.309} & \tcN\tv{.704}{.284} & \tcN\tv{.685}{.297} & \tcN\tv{.683}{.298}
      & \tcR\tv{.292}{.189} & \tcG\tvu{.565}{.174} & \tcG\tvu{.567}{.172} & \tcG\tvb{.569}{.181} & \tcR\tv{.381}{.216} & \tcN\tv{.475}{.221} & \tcN\tv{.475}{.220} \\
    Grid 4x4 w/o BBs
      & \tcR\tv{.699}{.244} & \tcG\tvu{.807}{.296} & \tcG\tvu{.807}{.289} & \tcN\tv{.760}{.291} & \tcN\tv{.782}{.272} & \tcN\tv{.771}{.282} & \tcN\tv{.771}{.282}
      & \tcR\tv{.577}{.151} & \tcG\tvb{.701}{.197} & \tcR\tv{.592}{.188} & \tcG\tvb{.699}{.154} & \tcR\tv{.548}{.189} & \tcN\tv{.623}{.188} & \tcN\tv{.623}{.188} \\
    BBs Only
      & \tcN\tv{.764}{.305} & \tcN\tv{.784}{.315} & \tcN\tv{.789}{.310} & \tcN\tv{.777}{.312} & \tcN\tv{.781}{.309} & \tcN\tv{.779}{.310} & \tcN\tv{.779}{.311}
      & \tcN\tv{.618}{.181} & \tcN\tv{.583}{.197} & \tcN\tv{.584}{.190} & \tcG\tvb{.688}{.130} & \tcR\tv{.503}{.195} & \tcN\tv{.595}{.190} & \tcN\tv{.595}{.190} \\
    BBs w/ 1x1 Grid
      & \tcR\tv{.185}{.143} & \tcG\tvu{.383}{.291} & \tcG\tvu{.404}{.285} & \tcN\tv{.327}{.268} & \tcN\tv{.321}{.268} & \tcN\tv{.325}{.268} & \tcN\tv{.323}{.268}
      & \tcR\tv{.641}{.237} & \tcG\tvu{.704}{.198} & \tcG\tvu{.738}{.193} & \tcG\tvb{.770}{.171} & \tcR\tv{.619}{.226} & \tcN\tv{.695}{.213} & \tcN\tv{.693}{.215} \\
    BBs w/ 4x4 Grid
      & \tcR\tv{.529}{.216} & \tcG\tvu{.786}{.190} & \tcG\tvu{.782}{.190} & \tcN\tv{.688}{.245} & \tcN\tv{.710}{.218} & \tcN\tv{.699}{.231} & \tcN\tv{.699}{.233}
      & \tcR\tv{.405}{.150} & \tcG\tvu{.539}{.168} & \tcG\tvu{.511}{.171} & \tcG\tvb{.572}{.138} & \tcR\tv{.397}{.160} & \tcN\tv{.485}{.173} & \tcN\tv{.485}{.173} \\
    BBs w/ 10x10 Grid
      & \tcR\tv{.495}{.252} & \tcG\tvu{.868}{.172} & \tcG\tvu{.873}{.156} & \tcN\tv{.740}{.271} & \tcN\tv{.751}{.260} & \tcN\tv{.745}{.265} & \tcN\tv{.745}{.266}
      & \tcR\tv{.256}{.094} & \tcG\tvb{.506}{.174} & \tcR\tv{.466}{.168} & \tcG\tvb{.480}{.168} & \tcR\tv{.339}{.175} & \tcN\tv{.409}{.186} & \tcN\tv{.410}{.185} \\
    BBs w/ 20x10 Grid
      & \tcR\tv{.429}{.220} & \tcG\tvu{.878}{.165} & \tcG\tvu{.881}{.146} & \tcN\tv{.727}{.282} & \tcN\tv{.731}{.274} & \tcN\tv{.729}{.278} & \tcN\tv{.729}{.278}
      & \tcR\tv{.225}{.079} & \tcG\tvb{.507}{.173} & \tcR\tv{.474}{.169} & \tcG\tvb{.463}{.190} & \tcR\tv{.341}{.177} & \tcN\tv{.402}{.194} & \tcN\tv{.402}{.193} \\
    BBs w/ 30x10 Grid
      & \tcR\tv{.386}{.225} & \tcG\tvu{.880}{.176} & \tcG\tvu{.879}{.160} & \tcN\tv{.713}{.301} & \tcN\tv{.718}{.298} & \tcN\tv{.714}{.302} & \tcN\tv{.717}{.298}
      & \tcR\tv{.213}{.069} & \tcG\tvb{.513}{.171} & \tcR\tv{.482}{.164} & \tcG\tvb{.461}{.198} & \tcR\tv{.343}{.176} & \tcN\tv{.403}{.196} & \tcN\tv{.402}{.196} \\
    \hline
    \end{tabular}}
\end{table*}
\paragraph{Impact of the Masking Colour.}
The masking colour determines how perturbed images are generated, affecting both their visual plausibility and the model behaviour approximated by the surrogate. 

First, we notice that for the \textbf{BBs Only} segmentation algorithm, the masking color has a negligible impact on consistency, insertion, and local fidelity, as confirmed by non-significant ANOVA tests (Table~\ref{tab:consistency_correctness_results}). This behavior is expected because word blocks constitute the primary salient components within textual documents, where characters are inherently black. Masking these areas with black does not introduce new salient structures, while replacing them with white (the dominant background color) minimises visual disruption. 

Second, regarding the deletion metric across the remaining algorithms (Table~\ref{tab:consistency_correctness_results}), utilising a black mask consistently minimises the score. This indicates that masking highly relevant areas with black induces a sharp, rapid decline in model confidence, which directly aligns with the metric's optimisation goal. Conversely, white or mean masking results in a more gradual drop in confidence. This phenomenon arises because black masks effectively erase the textual features entirely. Nevertheless, as the number of segments $d$ increases (e.g., from a $4\times4$ grid to a $30\times10$ grid), the impact of the masking color on deletion diminishes and loses statistical significance, as smaller segments naturally cause less severe individual disruptions. 

Third, white and mean masking strategies exhibit highly comparable performance, supported by non-significant Tukey's HSD tests across all evaluation metrics, with the sole exception of deletion. In terms of explanation convergence, white or mean colors improve the consistency curve's convergence speed in 7 out of 9 experimental configurations (Table~\ref{tab:consistency_correctness_results}). For the insertion metric, these two colors significantly outperform black in 8 out of 9 cases, often doubling the performance. A identical trend is observed for local fidelity, where white and mean masking significantly increase the linear regression's $R^2$ in 8 out of 9 cases. This demonstrates that preserving the document's background distribution avoids introducing out-of-distribution (OOD) artifacts that would otherwise distort the linear surrogate's training.

\paragraph{Impact of the Model Output.}
We next evaluate the impact of the model output used as the target of the LIME surrogate (Equation~\ref{eq:optimizationproblem}), comparing the raw \textit{logits} of the final classification layer with the \textit{probabilities} obtained by applying the softmax function. Using logits has a clear positive effect on the convergence of LIME explanations. They yield higher consistency AUC across all segmentation strategies (Table~\ref{tab:consistency_correctness_results}), and ANOVA tests confirm that these improvements are statistically significant in the configuration-level analysis.

Logits also lead to higher average local fidelity ($R^2$), meaning that the surrogate linear model better approximates the local behaviour of the classifier. This suggests that logits preserve output variation that softmax normalisation tends to compress or saturate. In contrast, the choice of output has little effect on the deletion and insertion metrics, with no statistically significant differences, indicating that logits do not substantially change the set of regions selected as important. Overall, logits improve the stability and surrogate fidelity of LIME, with limited evidence of an effect on perturbation-based correctness.

\paragraph{Impact of the Segmentation Strategy.}
The segmentation strategy has the strongest impact on LIME reliability because it defines both the interpretable units and the dimensionality $d$ of the surrogate regression problem. As shown in Table~\ref{tab:consistency_correctness_results}, coarse segmentations such as \textbf{Grid $4\times4$ w/o BBs} and \textbf{BBs Only} reach high consistency AUC values with smaller perturbation budgets, while \textbf{Quickshift} and very fine hybrid segmentations converge more slowly. This difference is mainly driven by the number of regions, since larger values of $d$ increase the size of the perturbation space $\{0,1\}^d$ and require more samples to estimate stable surrogate attributions, as confirmed by Figure~\ref{fig:nb_segment_vs_consistency}.

However, the correctness and local fidelity results show that segmentation quality is not only a matter of granularity. \textbf{BBs Only} provides meaningful OCR-based textual regions and achieves strong deletion and insertion scores, whereas superpixel methods may fragment text or merge document artifacts with the background. Overall, document-aware segmentation is useful not because it is intrinsically more reliable, but because it combines compact representations with meaningful document structure.

\section{\uppercase{Conclusions}}
\label{sec:conclusion}

Our study shows that LIME’s reliability in document image classification depends strongly on segmentation and the perturbation budget. Coarse representations yield stable explanations with fewer samples, while OCR-based regions align explanations with document content. Using logits improves consistency and local fidelity, whereas masking baselines introduce trade-offs between deletion, insertion, and fidelity. Kernel width primarily affects stability at small values, while the choice of distance metric has little influence.

Our findings highlight the importance of assessing explanation quality using complementary metrics. However, we acknowledge that our study is limited to a single ResNet-50 classifier and three document classes from RVL-CDIP. In future work, we will examine whether our findings generalise across datasets and architectures, compare segmentation strategies at matched granularity, and assess their usefulness to users.

\section*{\uppercase{Acknowledgements}}
{\small
This research was funded by Itesoft under the ANRT CIFRE PhD program and supported by the ACTUADATA project (No. 2022-2021-17014610), funded by the Nouvelle-Aquitaine Region, France and by the French National Research Agency (ANR) under the agreement "ANR-23-CE38-0016-01". This work was co-funded by the European Union under the HORIZON-WIDERA-2023-TALENTS-01-01 grant 101186647 — AI4DH. Views and opinions expressed are however those of the author(s) only and do not necessarily reflect those of the European Union. Neither the European Union nor the granting authority can be held responsible for them. We acknowledge the computing resources of the L3i laboratory at the University of La Rochelle, funded by the French government and the Nouvelle-Aquitaine Region.
}

\paragraph{Use of AI Assistance.}
{\small
We used Claude Opus 5.5 (Anthropic) for manuscript rephrasing and refinement, as well as code completion during implementation. The authors designed the experiments and conducted the analysis and interpretation of the results. All AI-assisted text and code were reviewed and edited by the authors, who take full responsibility for the content of this paper.
}
\bibliographystyle{apalike}
{\small
\bibliography{main}}

\end{document}